\documentclass[letterpaper]{article} 
\usepackage{aaai2027}  
\usepackage[hyphens]{url}  
\usepackage{graphicx} 
\usepackage{natbib}  
\usepackage{caption} 
\usepackage{algorithm}
\usepackage{algorithmic}

\usepackage{newfloat}
\usepackage{listings}
\DeclareCaptionStyle{ruled}{labelfont=normalfont,labelsep=colon,strut=off} 
\floatstyle{ruled}
\newfloat{listing}{tb}{lst}{}
\floatname{listing}{Listing}

\usepackage{booktabs}

\title{Preference-Guided Algorithms for Multi-objective Boolean Optimisation Problems}
\author {
    Manuel G. Carvalho \textsuperscript{\rm 1}, 
    Vasco Manquinho\textsuperscript{\rm 1}, 
    Andreia P. Guerreiro\textsuperscript{\rm 1}\corresponding
}
\affiliations {
    \textsuperscript{\rm 1}INESC-ID, Instituto Superior T\'ecnico - Universidade de Lisboa, Portugal\\
    manuel.g.carvalho@tecnico.ulisboa.pt, vasco.manquinho@tecnico.ulisboa.pt, andreia.guerreiro@tecnico.ulisboa.pt
}

\usepackage{eurosym}

\newcommand{\Zd}{\mathbb{Z}_{\geqslant 0}^d}

\newcommand{\pprec}{\prec\mkern-5mu\prec}
\newcommand{\zerone}{\{0, 1\}}
\newcommand{\nx}{\overline{x}}
\newcommand{\incfloor}[1]{\lfloor #1 + 1 \rfloor}

\usepackage{amsmath}
\usepackage{amssymb}
\usepackage{xspace}

\usepackage{caption}
\usepackage{subcaption}

\newcommand\scalemath[2]{\scalebox{#1}{\mbox{\ensuremath{\displaystyle #2}}}}

\begin{document}

\maketitle

\begin{abstract}
Multi-Objective Boolean Optimisation (MOBO) problems have seen a recent surge of approaches that employ SAT-based techniques to enumerate all Pareto-optimal solutions. Propositional logic strategies have been shown to be effective in solving these problems, particularly for highly constrained instances. However, when the number of Pareto-optimal solutions is high, computing the whole Pareto front may be undesirable due to the required computational effort, and the user may not be interested in analysing all optimal solutions. 

In MOBO problems, it is difficult to define a strict order of preference among objective functions. However, it is often easier for users to define preferred points in the objective space that represent a trade-off between the different objectives. Hence, an alternative to enumerating the entire Pareto front is to find a good approximation to these user preferences.
A strategy that has proven successful in the multi-objective optimisation field is incorporating quality indicators into the search for such approximations. In this work, we propose new SAT-based algorithms for MOBO problems where the goal is to find the best approximation to the user preferences. These new algorithms compute a set of solutions of limited size that minimises the IGD$^+$ indicator parameterised with user preferences. Moreover, our new algorithms are shown to find a solution set that approximates such user preferences, while being significantly faster to compute than state-of-the-art approaches that enumerate the Pareto front.
\end{abstract}


\section{Introduction}\label{sec:1}

Many real-world optimisation problems involve multiple, conflicting objectives, such as minimising cost and minimising time when looking for the best path from home to work. These are known as multi-objective optimisation problems, and they typically have multiple Pareto-optimal solutions, for which it is not possible to improve an objective without degrading another one~\cite{ehrgott2005multicriteria}. The image set of all Pareto-optimal solutions is known as the Pareto front. Such a set may be very large and may even be of exponential size~\cite{bokler2017output, figueira2017easy}. Hence, computing the full Pareto front may be undesirable, particularly if the Decision Maker (DM)\footnote{Decision Maker refers to the person or entity that is interested in finding the solutions to the multi-objective optimisation problem. In some contexts, it is referred to as the user of the tool/algorithm.} can provide preference information and/or is only interested in analysing a few solutions. In such scenarios, methods that enumerate the full Pareto front may waste too much time searching for solutions that are not interesting to the DM. 
In contrast, methods that search for a subset of the most preferable solutions (when preference information is available), are expected to be more effective.

Recently, several algorithms for multi-objective optimisation based on Propositional Satisfiability (SAT)~\cite{biere2009handbook} have been proposed~\cite{soh2017solving, cortes2024slide, guerreiro2023exact, jabs2022maxsat} and have proven effective particularly for highly constrained problems. However, most of them focus on finding the full Pareto front, even if DM preference information is available before the optimisation phase.

Some approaches in the field of multi-objective optimisation instead attempt to look for a representation (or at least a good approximation) of the Pareto front. Some successful ones use quality indicators to guide the search process (\emph{e.g.}, within Evolutionary Multi-Objective Algorithms~\cite{BeumeNE07,DBLP:conf/cec/LopezC16}, in scalarisation methods~\cite{PaqueteSSL22}). Quality indicators map a set of solutions to a real value, which may reflect the proximity of the set to, and its distribution along, the Pareto front~\cite{zitzler2008quality,DBLP:journals/csur/LiY19,guerreiro2023theoretical}. Indicator-based approaches attempt to find a subset of solutions that maximises/minimises a given quality indicator, thus guiding and limiting the search for Pareto-optimal solutions.

The IGD$^+$~\cite{ishibuchi2015modified} is a well-known quality indicator that evaluates the quality of a point set relative to a given reference point set. It has fairly good properties, such as weak Pareto-compliance, low computational cost, and the reference set can be used to incorporate preference information from the DM. On the one hand, if such a reference set represents an estimation of the Pareto front (\emph{e.g.}, \cite{DBLP:conf/cec/LopezC16,DBLP:journals/eor/FigueiraLTW10}), then finding a subset of solutions minimising the IGD$^+$ indicator leads to finding a good representation/approximation of the Pareto front. On the other hand, if the reference set represents preference information provided by the DM where the reference points (in this case also known as aspiration levels) represent desirable (trade-off) solutions~\cite{wierzbicki1980use}, then finding a subset of solutions minimising the IGD$^+$ indicator leads to finding the most preferable solutions to the DM.

This paper proposes new SAT-based algorithms for multi-objective optimisation problems that use IGD$^+$ to guide the search process. 
Hence, depending on how the reference point set is constructed, the new algorithms can be used either to find a good representation (or an approximation) of the Pareto front, or to find a set of the most preferable solutions for the DM. The paper is organised as follows. Section~\ref{sec:2} provides background information and Section~\ref{sec:3} explores relevant state-of-the-art algorithms. Section~\ref{sec:4} details the proposed algorithms, while Section~\ref{sec:5} experimentally compares them to the state-of-the-art. Section~\ref{sec:6} concludes the paper.

\section{Background}\label{sec:2}

This section provides relevant background information. Section~\ref{sec:2moo} introduces Multi-Objective Boolean Optimisation (MOBO) problems and related definitions, and discusses quality indicators with a focus on the IGD$^+$ indicator. Section~\ref{sec:2maxsat} covers 
propositional logic and MaxSAT definitions.

\subsection{Multi-Objective Optimisation}\label{sec:2moo}

\subsubsection{Multi-Objective Boolean Optimisation}\label{sec:2mobo}%
Given $n$ Boolean variables ($x_1, \dots, x_n\in\zerone$), the goal of MOBO is to find assignments to such variables that minimise $d$ linear objective functions and satisfy $m$ linear Pseudo-Boolean constraints~\cite{roussel2021pseudo,guerreiro2023exact}:
\begin{equation}
    \begin{aligned}
        \min & & f(x)  = (f_1(x),~\ldots,~f_d(x)), \\
        \text{subject to} & & (c_1(x)\geqslant b_1,~\ldots,~c_m(x) \geqslant b_m), \\
        & & x \in \zerone^n.
    \end{aligned}
\end{equation}
The objective functions map each assignment in the decision space ($\zerone^n$) to a point in the objective space ($\Zd$). Such functions and Pseudo-Boolean constraints are defined over a set of literals, which can be any Boolean variable ($x_i$) or its negation ($\nx_i$). The objective function coefficients, as well as the coefficients and right-hand side of the constraints, are assumed to be non-negative integers. A solution is feasible if the corresponding assignment satisfies all $m$ constraints, and the set of feasible solutions is represented as $X \subseteq \zerone^n$.

In MOBO, solutions are compared based on their evaluation according to the objective functions and on the Pareto dominance relation defined over the objective space~\cite{ehrgott2005multicriteria, deb2001multi}. In such relation, a point $a \in \Zd$ weakly dominates $b \in \Zd$ ($a \preceq b$) if $a_i \le b_i$ for all $i \in \{1 \ldots d\}$, strictly dominates ($a \prec b$) if $a \preceq b$ and $b \npreceq a$, and strongly dominates ($a \pprec b$) if $a_i < b_i$ for all $i \in \{1 \ldots d\}$~\cite{guerreiro2020analysis}. Two points are incomparable~\cite{ehrgott2005multicriteria} if neither weakly dominates the other. These relations extend to sets of points~\cite{zitzler2003performance}: $A$ weakly dominates $B$ ($A \preceq B$) if each $b \in B$ is weakly dominated by some $a \in A$, and strictly dominates if $A \preceq B$ but $B \npreceq A$.

Given a solution $x \in X$, if there is no solution $y \in X$ such that $f(y)$ strictly dominates $f(x)$ (i.e., $\nexists_{y \in X}: f(y) \prec f(x)$), then $f(x)$ is said to be a non-dominated point and $x$ is said to be a Pareto-optimal (or efficient) solution. The set of all such solutions is known as the Pareto set. The image of this set of solutions in the objective space is called the Pareto front.

Frequently, when DM preferences are unknown, the goal in MOBO is to enumerate the Pareto front (i.e., to find a solution for each Pareto-front point). Alternatively, to reduce computational costs, the goal is to find a good representation, i.e., a smaller subset of the Pareto front that is well-spread along such front or, at least, to find a good approximation, i.e., a subset of (solutions mapping to a set of) points that is close to and well-distributed along the Pareto front. One such approach is to find a set that is a ($1+\varepsilon$)-approximation of the Pareto front~\cite{guerreiro2023exact}. A set of feasible solutions $A_{\varepsilon} \subseteq X$ is a ($1+\varepsilon$)-approximation set if the following holds for every objective function $f_i$:
\begin{equation}\label{eq:approx}
    \forall_{x \in X}, \exists_{a \in A_{\varepsilon}} : f_i(a) \leq (1+\varepsilon)f_i(x), i \in \{1, \ldots, d\}.
\end{equation}

\subsubsection{Quality Indicators}\label{sec:2qi}

A quality indicator is a measure that maps a set of points in the objective space to a value that effectively evaluates that set~\cite{zitzler2008quality,afsar2023many}. It can be used for performance assessment of optimisation algorithms~\cite{zitzler2003performance} and to guide and limit the search for optimal solutions in multi-objective optimisation problems, helping to obtain a set that approximates the Pareto front. The assigned value generally reflects how close the set is to the Pareto front and how well its points are distributed along the Pareto front.

Various properties can be considered when assessing the effectiveness of quality indicators, including computational cost and monotonicity~\cite{zitzler2008quality,guerreiro2023theoretical}, which determines whether certain relations are preserved. For instance, given two point sets $A, B \subset \Zd$, if $A$ strictly dominates $B$ ($A \prec B$) and the indicator is strictly monotonic with respect to Pareto dominance, then $A$ is assigned a better value than $B$, meaning the indicator is Pareto-compliant. If the indicator is monotonic only with respect to weak Pareto dominance ($A \preceq B$), then it is said to be weakly Pareto-compliant.

\begin{figure}[t]
    \centering
    \includegraphics[height=0.25\textwidth]{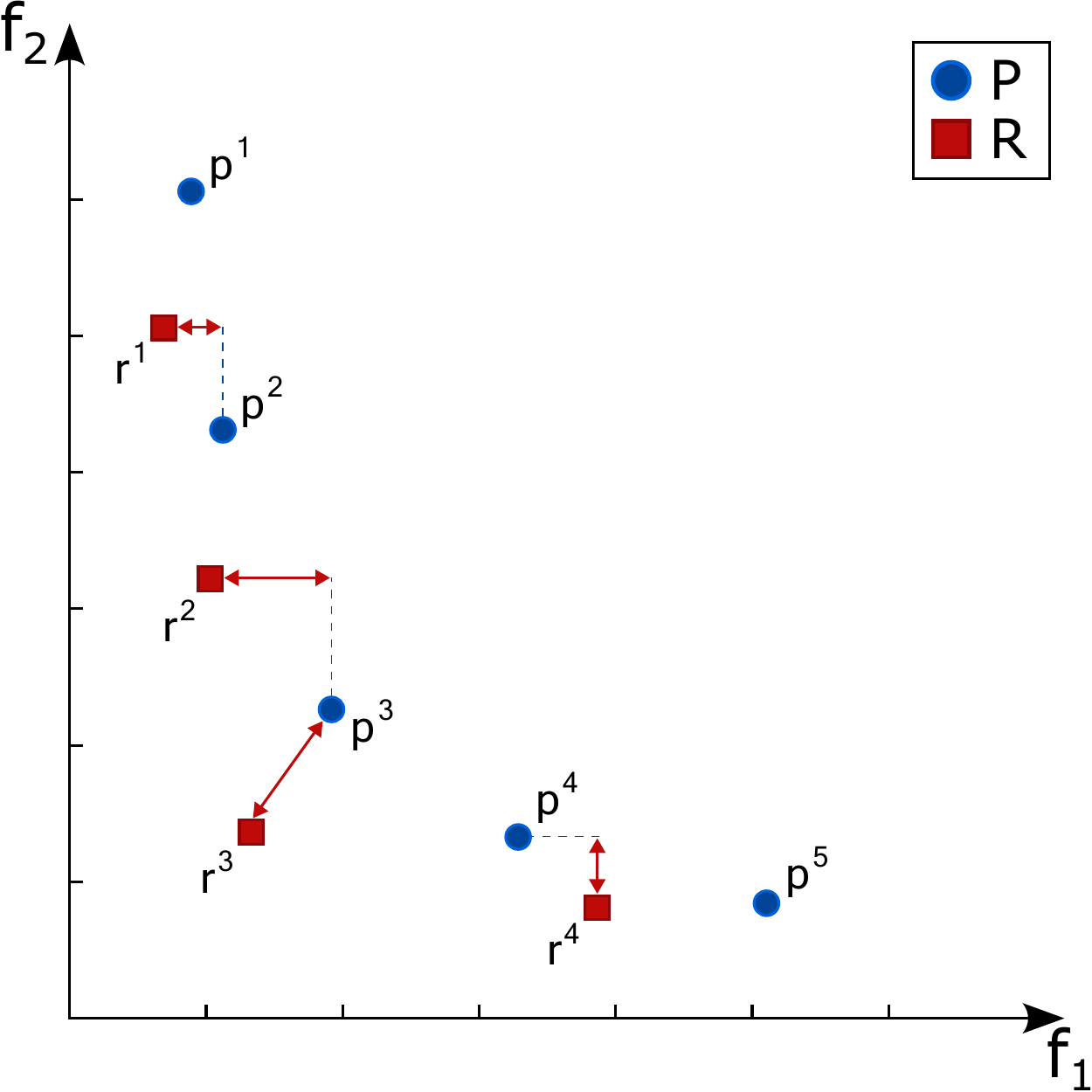}
    \caption[IGD$^+$]{IGD$^+$ distances (red arrows) for a point set $P$ given a reference set $R$.}
    \label{fig:QI1}
\end{figure}

There are several well-known quality indicators such as the hypervolume indicator~\cite{zitzler1998multiobjective} and the $\varepsilon$-indicator~\cite{zitzler2003performance}. However, in this work, we focus on the modified Inverted Generational Distance (IGD$^+$) indicator~\cite{ishibuchi2015modified} because it can easily incorporate DM preference information expressed as (desirable) reference points, and has some good properties. Given a reference set $R\subset\Zd$, the IGD$^+$ value of a point set $P\subset\Zd$ is the average of the distances $\delta(r,p)$ between each reference point $r \in R$ and the closest point to $r$ in $P$:
\begin{equation}\label{eq:igd}
    IGD^+(P, R)=\frac{1}{|R|} \sum_{r \in R} \min _{p \in P} \delta(r, p), 
\end{equation}
where the distance $\delta(r,p)$ is based on the Euclidean distance but only considering the components of $p$ that are greater than or equal to the components of $r$:
\begin{equation}
\scalemath{0.83}{
    \delta(r, p)=\sqrt{\left(\max \left\{p_1-r_1, 0\right\}\right)^2+\ldots+\left(\max \left\{p_m-r_m, 0\right\}\right)^2}.
    }
    \label{eq:dist}
\end{equation}

Figure~\ref{fig:QI1} illustrates how the IGD$^+$ distances are calculated for a given set $P$ and reference set $R$. For example, $p^2$ is the closest point to $r^1$ and, in this case, the distance between $p^2$ and $r^1$ is solely determined by their values in $f_1$ (since $p^2$ has a lower value than $r^1$ in $f_2$). 
On the other hand, the distance between $p^3$ and $r^3$ is computed using both components. This figure also shows that, this indicator is sensitive to the reference set.

The IGD$^+$ is weakly Pareto-compliant, which means that, if two sets $P,Q\subset\Zd$ are such that $P$ weakly dominates $Q$, then IGD$^+(P,R) \leqslant$ IGD$^+(Q,R)$. 
Note, however, that if $P$ weakly dominates the reference set $R$, then IGD$^+(P,R)=0$.
Another advantage of the IGD$^+$ is the low computational cost of $\mathcal{O}(|P|\cdot|R|)$.

\subsection{Propositional Satisfiability and Maximum Satisfiability}\label{sec:2maxsat}

In Propositional Satisfiability (SAT)~\cite{biere2009handbook}, the goal is to decide if a Boolean formula in Conjunctive Normal Form (CNF) is satisfiable. A CNF formula consists of a conjunction of clauses $\phi = \{c_1, c_2, \ldots, c_m\}$, each being a disjunction of literals (e.g., $(x_1 \vee \nx_2)$). A clause can be satisfied if at least one literal in it yields a true value, and the formula $\phi$ is satisfiable if there exists an assignment to the variables that satisfies every clause in $\phi$ (i.e., a model of $\phi$). Otherwise, $\phi$ is unsatisfiable. For example, $\phi = \{(x_1 \vee x_2),~(\nx_2 \vee x_3),~(x_2 \vee x_3),~(\nx_1 \vee \nx_3)\}$ is satisfiable under the model $\nu = \{x_1 = 0,~x_2 = 1,~x_3 = 1\}$.

Maximum Satisfiability (MaxSAT)~\cite{DBLP:series/faia/LiM21,DBLP:series/faia/BacchusJM21} is a generalisation of SAT, where the goal is to find a model that satisfies a set of hard clauses, while satisfying as many soft clauses as possible. MaxSAT problems with a set of hard clauses are also known as Partial MaxSAT when every soft clause has a weight of 1 or Weighted Partial MaxSAT if at least one soft clause has a weight greater than 1. 
Let $\phi = (\phi_h, \phi_s)$ denote a Partial MaxSAT formula such that $\phi_h = \{(\nx_1 \vee \nx_2), (\nx_1 \vee \nx_3), (\nx_2 \vee x_3)\}$ and $\phi_s = \{(x_1), (x_2), (x_3)\}$. The assignment $\nu = \{x_1 = 0, x_2 = 1, x_3 = 1\}$ is an optimal solution to $\phi$ since it satisfies all hard clauses $\phi_h$ and has a cost of 1 (i.e., does not satisfy one soft clause in $\phi_s$). In this case, no assignment satisfies all hard and soft clauses in $\phi$.

Many algorithms for MaxSAT problems work by iteratively calling a SAT solver until an optimal solution is found, such as linear and binary search algorithms~\cite{le2010sat4j, fu2006solving,DBLP:series/faia/BacchusJM21}. Another approach 
is to find the minimal set of clauses whose removal makes the rest of the formula satisfiable. This set is known as a Minimal Correction Subset (MCS)~\cite{marques2013computing}. A subset $\mathcal{C} \subseteq \phi_s$ is an MCS if $\phi_h \cup (\phi_s \setminus \mathcal{C})$ is satisfiable and $\forall_{c \in \mathcal{C}},~\phi_h \cup (\phi_s \setminus (\mathcal{C} \setminus \{c\}))$ is unsatisfiable. If a model $\nu$ satisfies $\phi_h \cup (\phi_s \setminus \mathcal{C})$, it is said that $\nu$ corresponds to the MCS $\mathcal{C}$. Additionally, if the MCS $\mathcal{C}$ is of minimum size, then $\nu$ is an optimal solution to $\phi$. As such, finding an optimal solution to a MaxSAT problem can be done by enumerating all MCSs of the formula~\cite{previti2017improving, gregoire2018boosting} and determining a model $\nu$ corresponding to a minimum-size MCS $\mathcal{C}$.

\section{Related Work}\label{sec:3}

This section describes relevant state-of-the-art approaches for solving MOBO problems. Section~\ref{sec:3maxsat} focuses on algorithms that use SAT-based techniques to find the whole Pareto front or to compute an approximation. Section~\ref{sec:3qi} discusses approaches that use quality indicators to search for a representation (or an approximation) of the Pareto front.

\subsection{Propositional Logic Approaches}\label{sec:3maxsat}

Several SAT-based algorithms have been proposed to solve Multi-Objective Boolean Optimisation (MOBO). In many cases, these algorithms follow similar approaches as used for solving MaxSAT~\cite{cortes2023new,jabs2022maxsat,cortes2024slide}.
One such method~\cite{soh2017solving} computes the Pareto front by transforming the original problem into a CNF formula through order encoding~\cite{tamura2013compiling, tamura2009compiling} and enumerating the $P$-minimal models which are in one-to-one correspondence to points in the Pareto front. This algorithm encodes the objective functions using unary encodings~\cite{DBLP:conf/cp/BailleuxB03,DBLP:conf/cp/0001MM15} where the value of each objective function is represented using Boolean variables corresponding to threshold comparisons: for each value that objective $i$ may take, $v\in f_i(X)$, the variable $y_{i,v}$ represents whether $f_i(\nu) \geqslant    v$ holds ($y_{i,v}=1$) or not  ($y_{i,v}=0$) for some assignment $\nu$. The order encoding enforces a monotonic ordering between these variables, ensuring that if $y_{i,v} = 1$, then $y_{i,v'} = 1$ for all $v' < v$.

Another approach is the $Slide\&Drill$ algorithm~\cite{cortes2024slide}, that alternates between $drill$ steps that identify points that dominate currently known points and a $slide$ procedure that promotes mutually non-dominated points, increasing spread across the objective space. This process yields a progressively refined approximation of the Pareto front, producing a well-distributed set even when terminated early.

A more recent approach~\cite{guerreiro2023exact} extends the order encoding framework using MCSs to establish a one-to-one correspondence with Pareto-optimal points. To mitigate the computational cost of full MCS enumeration, the authors propose approximation algorithms to compute an approximate Pareto front by simplifying the encoding. Two variants are introduced: an interval-based approximation that discretises objective domains, and a coefficient-based one that consists of modifying function coefficients. The resulting set is guaranteed to be a $(1+\varepsilon)$-approximation set of the true Pareto front, offering a controllable trade-off between accuracy and runtime. Another related (bi-objective) MaxSAT approach~\cite{jabs2022maxsat} incrementally optimises one objective while bounding the other, efficiently tracing the Pareto front through a guided SAT-based search. Overall, while some propositional logic methods aim for completeness~\cite{soh2017solving, jabs2022maxsat}, others, such as~\cite{guerreiro2023exact, cortes2024slide}, focus on generating high-quality, well-distributed subsets, ensuring good approximations even under limited runtimes.

\subsection{Quality Indicator-based Approaches}\label{sec:3qi}

Several algorithms have employed quality indicators to guide the search for well-distributed solutions in multi-objective optimisation. Among them, the hypervolume and IGD$^+$ indicators have been successful when integrated into evolutionary algorithms~\cite{BeumeNE07, DBLP:conf/cec/LopezC16}. In these algorithms, a fixed-size set of solutions is iteratively updated by generating new solutions and discarding those that contribute the least the chosen indicator. 
The hypervolume indicator has also been used to guide systematic search methods. In a branch-and-bound approach~\cite{jesus2021design}, the hypervolume is applied to select which sub-problems to explore next, prioritising nodes whose lower bound points contribute the most to the overall hypervolume. Another method uses the hypervolume as a scalarisation function to iteratively transform a bi-objective problem into single-objective sub-problems~\cite{PaqueteSSL22}. By solving these scalarisation problems and selecting the points that contribute most hypervolume to the current set, the algorithm efficiently approximates the Pareto front, guaranteeing a $(1 - 1/{e})$-approximation if terminated early~\cite{guerreiro2016greedy}.

\section{IGD$^+$-based Algorithms}\label{sec:4}

In this section, we propose new SAT-based algorithms for MOBO problems that use the IGD$^+$ indicator to find a good set of solutions for a DM that expresses his/her preferences a priori as a set of reference points. In practice, the algorithms compute a subset of points $P \subset \Zd$ of at most $m\in \mathbb{Z}_{>0}$ points that minimises the IGD$^+$ given a reference set $R \subset \Zd$ of size $m$. To do this, we want to find the closest feasible point $p \in P$ to each reference point $r \in R$ w.r.t. the distance in Equation~\eqref{eq:dist}.
The set $P$ is guaranteed to be a subset of the Pareto front as long as no point in $R$ is dominated by such front. In any case, the DM may accept set $P$ or, can learn about the feasible space and refine his/her preferences.

We present two approaches for computing $P \subset \Zd$: an iterative approach that prioritises one reference point $r \in R$ at a time (Section~\ref{sec:4igditr}), and an alternative approach that considers all reference points simultaneously (Section~\ref{sec:4igdsim}).
In both algorithms, objective function values are represented using a unary encoding similar to the one introduced in Section~\ref{sec:3maxsat}.

\subsection{Iterative Approach}
\label{sec:4igditr}

Let $\phi$ be a CNF formula  that encodes the problem constraints and the objective functions, $f = (f_1, \ldots, f_d)$, of a MOBO problem. Let $Y$ be the set of variables representing the (integer) values of the functions in the unary encoding, and $R$ be a reference set provided by the DM. The iterative approach consists in selecting a reference point $r\in R$ in each iteration and finding the solution $\nu$ with corresponding point $p=f(\nu)$ that satisfies the formula $\phi$ and minimises the distance $\delta(r, p)$ (Equation~\eqref{eq:dist}). To do so, we iteratively look for a new point $p' \in \Zd$ that is progressively closer to $r$ by preventing points farther away from $r$ than the closest known point to $r$ from being generated.  
This is achieved by  adding clauses that block certain regions of the objective space. For example, given $y_{1,1},y_{2,3}\in Y$, the clause $(\bar{y}_{1,1} \vee \bar{y}_{2,3})$ blocks the region weakly dominated by point (1,3).

\begin{figure}
    \centering
    \begin{subfigure}[t]{0.25\textwidth}
    \includegraphics[scale=0.18]{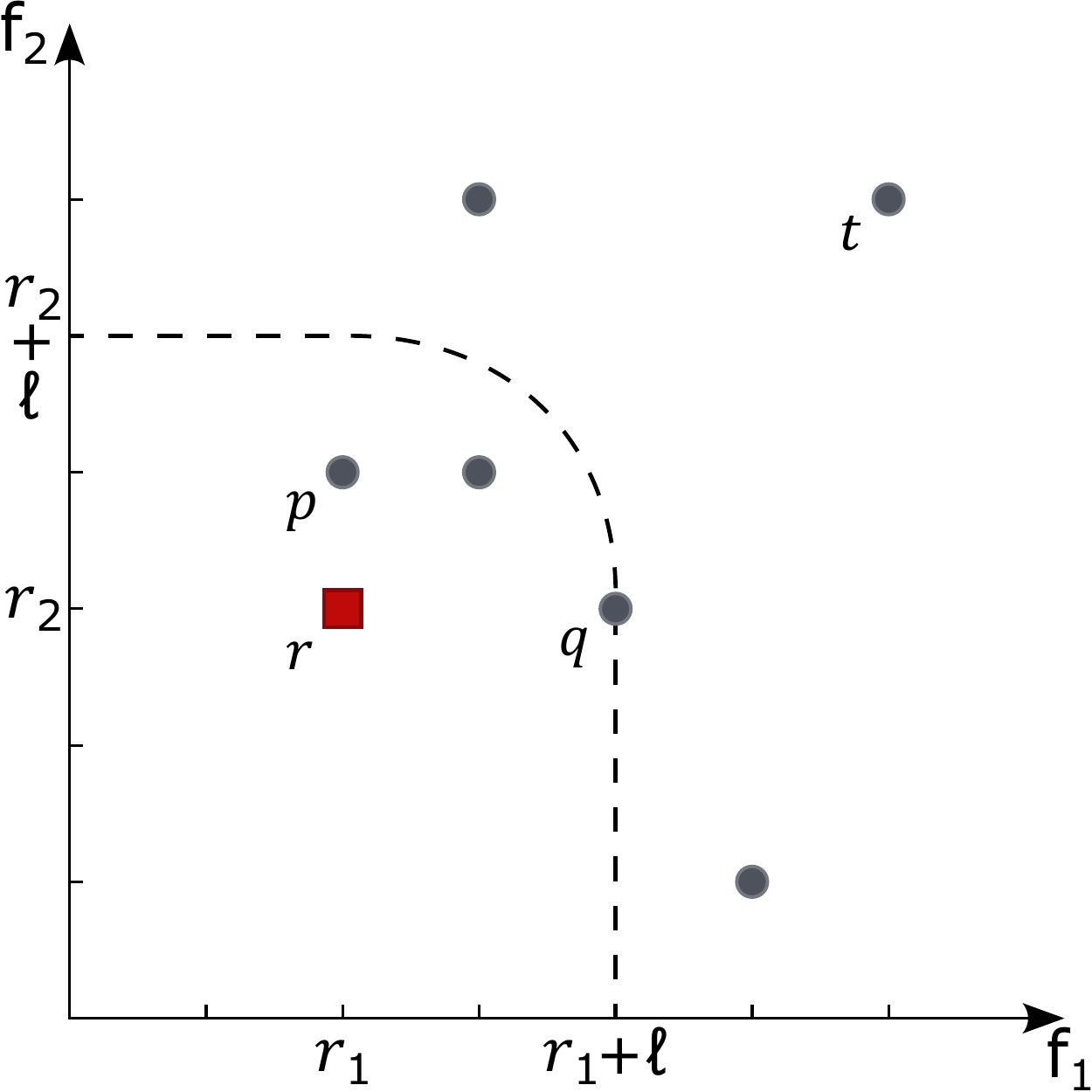}\caption{Feasible space}\label{fig:RP1}
    \end{subfigure}%
    \begin{subfigure}[t]{0.25\textwidth}
    \includegraphics[scale=0.18]{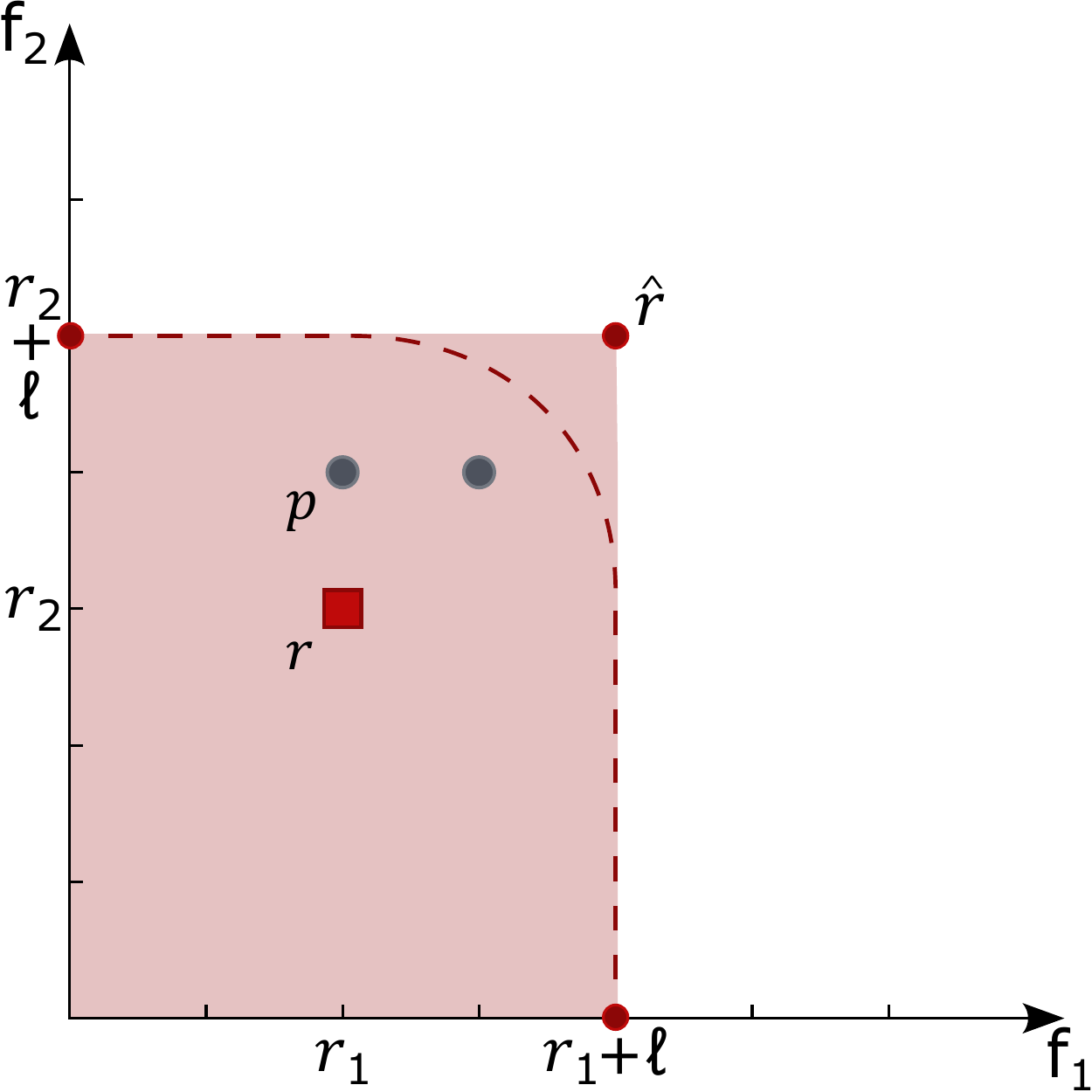}\caption{Pruning in the axis}\label{fig:RP2}
    \end{subfigure}
    \caption[Blocked Region Example]{Example with two objective functions, a reference point $r$, feasible points (e.g., $p, q$) and a dashed line representing the distance $\ell$ from $r$ to $q$ according to Equation~\ref{eq:dist}.}
    \label{fig:OneRefPoint}
\end{figure}

Figure~\ref{fig:OneRefPoint} illustrates the key region that is blocked throughout our approach for any given reference point. Consider the feasible (objective) space and the reference point $r$ (red square) in Figure~\ref{fig:RP1}. Suppose that the algorithm finds a solution corresponding to point $q$ where $\delta(r,q)=\ell$. The dashed line represents all points in the objective space at distance $\ell$ from $r$. 
Since the objective functions are encoded using a combination of a unary and an order encoding (see Section~\ref{sec:3maxsat}), points outside of the highlighted area with upper corner $\hat{r}=(r_1+\ell,r_2+\ell)$ in Figure~\ref{fig:RP2} can be pruned by adding $d$ clauses that block any point weakly dominated by at least one of the points along the axis: $(\hat{r}_1, 0, \ldots, 0)$, $(0, \hat{r}_2, \ldots, 0)$, $\ldots$, $(0, \ldots, 0, \hat{r}_d)$. 
Following this step, one can call a SAT solver to find a point closer to $r$ (e.g., point $p$). A point $p$ is said to minimise the distance $\delta(r,q)=\ell$ when the SAT call returns unsatisfiable or when the distance to $r$ is 0. Note that this approach approximately blocks regions, as the points inside the highlighted region at a distance greater than $\ell$ are not blocked. Other approaches to block these regions more accurately have been tested, but there was little to no advantage to performing such an extra step. 

To compute a subset $P \subset \Zd$ that minimises the IGD$^+$ indicator with respect to the reference set $R$ (see Equation~(\ref{eq:igd})), we iteratively apply the approach previously described to find the closest point $p$ to each reference point $r \in R$. Additionally, we keep track of, and update, the closest point and respective distance not only for the current reference point $r$ but for all other reference points as well. Algorithm~\ref{alg:min_igd_itr} details this iterative approach. Given an input reference set $R$, it computes the set $P$ that contains pairs of solutions and their respective images in the objective space such that it minimises IGD$^+(P, R)$. For simplicity, $P$ will be loosely referred to as the point set of such images.

\begin{algorithm}[t]
\footnotesize
\caption[IGD$^+$Itr]{Iterative approach to compute the set $P$ that minimises IGD$^+(P,R)$ given the reference set $R$}
\label{alg:min_igd_itr}
\begin{algorithmic}[1]
\REQUIRE $\phi, f = \{f^1, \ldots, f^d\}, Y, R = \{r^1, \ldots, r^m\}$
\ENSURE $P = \{(\nu^1, f(\nu^1)), \ldots, (\nu^m, f(\nu^m))\}$
\STATE $L = \{\ell_{min}^1,~\ldots,~\ell_{min}^m\} \gets \{\infty,~\ldots,~\infty\}$\label{line:lmin_init_itr}
\STATE $(\nu^1, \ldots, \nu^m) \gets (null, \ldots, null)$
\STATE $(p^1, \ldots, p^m) \gets (null, \ldots, null)$\label{line:p_init_itr}
\FOR{$i \gets 1$ to $m$}\label{line:for_r_itr}
    \STATE $\phi' \gets \emptyset$\label{line:phi'_init_itr}
    \REPEAT \label{line:repeat_itr}
        \STATE $(s, \nu) \gets \text{SAT}(\phi \cup \phi')$
        \IF{$s = \mbox{\tt SAT}$}\label{line:sol_found_itr}
            \STATE $p \gets f(\nu)$
            \STATE $\phi \gets \phi \cup \texttt{blockRegion}(Y, \{p\})$\label{line:blockp_igd+_itr}
            \FOR{$j \gets i$ to $m$}\label{line:loop_itr}
                \IF{$\delta(r^j, p) \leq \ell_{min}^j$}\label{line:ifl_igd+_itr}
                    \STATE $(\nu^j, p^j, \ell_{min}^j) \gets (\nu, p, \delta(r^j, p))$\label{line:storep_itr}
                \ENDIF
            \ENDFOR\label{line:stop_loop_itr}
            \FOR{$k \gets 1$ to $d$}\label{line:edges_loop}
                \STATE $e \gets (0, \ldots, 0)$
                \STATE $e_k \gets r^i_k + \incfloor{\ell^i_{min}}$\label{line:edges_igd+_itr}
                \STATE $\phi' \gets \phi' \cup \texttt{blockRegion}(Y, \{e\})$\label{line:blocke_igd+_itr}
            \ENDFOR
        \ENDIF
    \UNTIL{$s = \mbox{\tt UNSAT} \lor \ell_{min}^i = 0$}\label{line:unsat_igd+_itr}
\ENDFOR
\RETURN $P = \{(\nu^1, p^1), \ldots, (\nu^m, p^m)\}$
\end{algorithmic}
\end{algorithm}

Algorithm~\ref{alg:min_igd_itr} starts by initialising the set of $m$ distances, $L = \{\ell_{min}^1,~\ldots,~\ell_{min}^m\}$ and the (solution and the respective) closest point to each reference point (lines~\ref{line:lmin_init_itr}-\ref{line:p_init_itr}). Next, it iterates through each of the $m$ reference points (line~\ref{line:for_r_itr}) to compute the corresponding closest feasible point (lines~\ref{line:repeat_itr}-\ref{line:unsat_igd+_itr}). Iteration $i$ finds the closest point $p^i$ to the reference point $r^i$ (and a solution $\nu^i$ mapping to such point, \emph{i.e.}, such that $f(\nu^i)=p^i$) and initialises an empty set of temporary blocking clauses $\phi'$. Afterwards, whenever the current formula $(\phi\cup\phi')$ is satisfiable (\emph{i.e.}, $s=$ {\tt SAT}) and a new solution $\nu$ is found (line~\ref{line:sol_found_itr}), the region dominated by its image (\emph{i.e.}, by $p=f(\nu)$) is permanently blocked through the \texttt{blockRegion} function\footnote{see the details in Appendix~\ref{appendix:block_region}}
(line~\ref{line:blockp_igd+_itr}) by generating a clause with the unary-encoding variables.
Moreover, if $p$ is closer to $r^j$ than $p^j$,  where $j\in\{i,\dots,m\}$, then the closest known point $p^j$ to $r^j$, the corresponding solution $\nu^j$ and distance $\ell^j_{min}$ are updated (lines~\ref{line:loop_itr}-\ref{line:stop_loop_itr}). Keeping track of the closest points to all reference points allows us to add the clause in line~\ref{line:blockp_igd+_itr} permanently to $\phi$, instead of temporarily to $\phi'$. Finally, we temporarily block the objective space outside of the highlighted area in Figure~\ref{fig:RP2}, considering only the reference point $r^i$ and respective distance $\ell_{min}^i$ (lines~\ref{line:edges_loop}-\ref{line:blocke_igd+_itr}). Note that the region blocked does not correspond exactly to that area, since the distance is incremented and floored ($\incfloor{\ell_{min}^i}$). This ensures that the point $e$ defining the region to be blocked has integer coordinates (recall that the objective functions are integer-valued).
Additionally, this blocking must be temporary, since the blocked region may contain feasible solutions that are the closest ones to other reference points. Since $\phi'$ is reset at the start of each iteration, the procedure is safe. Finally, the closest solution to a reference point $r^i$ can be considered as found whenever $\phi \cup \phi'$ becomes unsatisfiable or $\ell^i_{min}$ is 0 (line~\ref{line:unsat_igd+_itr}).
\begin{figure}
    \centering
    \begin{subfigure}[t]{0.25\textwidth}
    \includegraphics[scale=0.18]{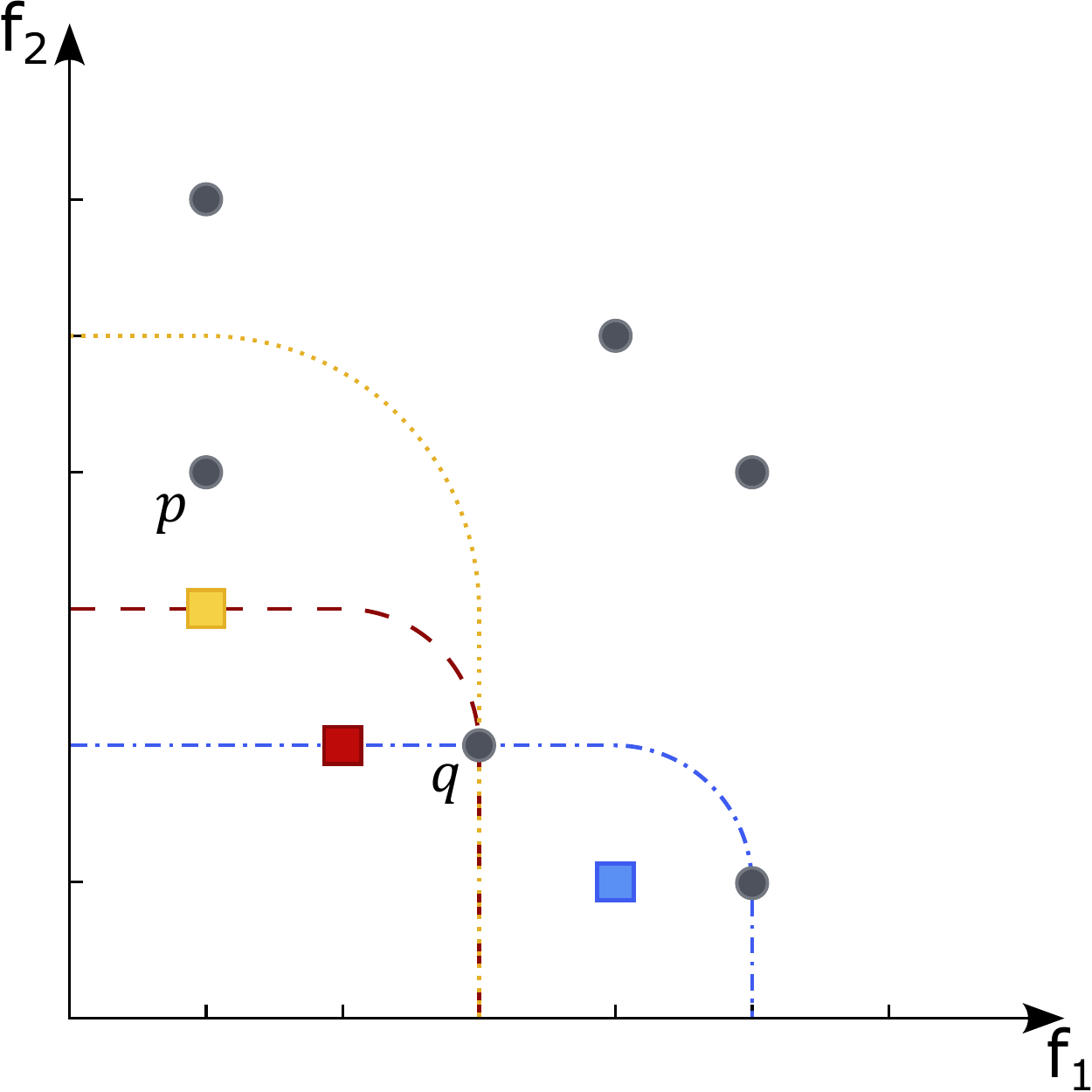}
    \caption{Feasible space}\label{fig:MRP1}
    \end{subfigure}%
    \begin{subfigure}[t]{.25\textwidth}
    \includegraphics[scale=0.18]{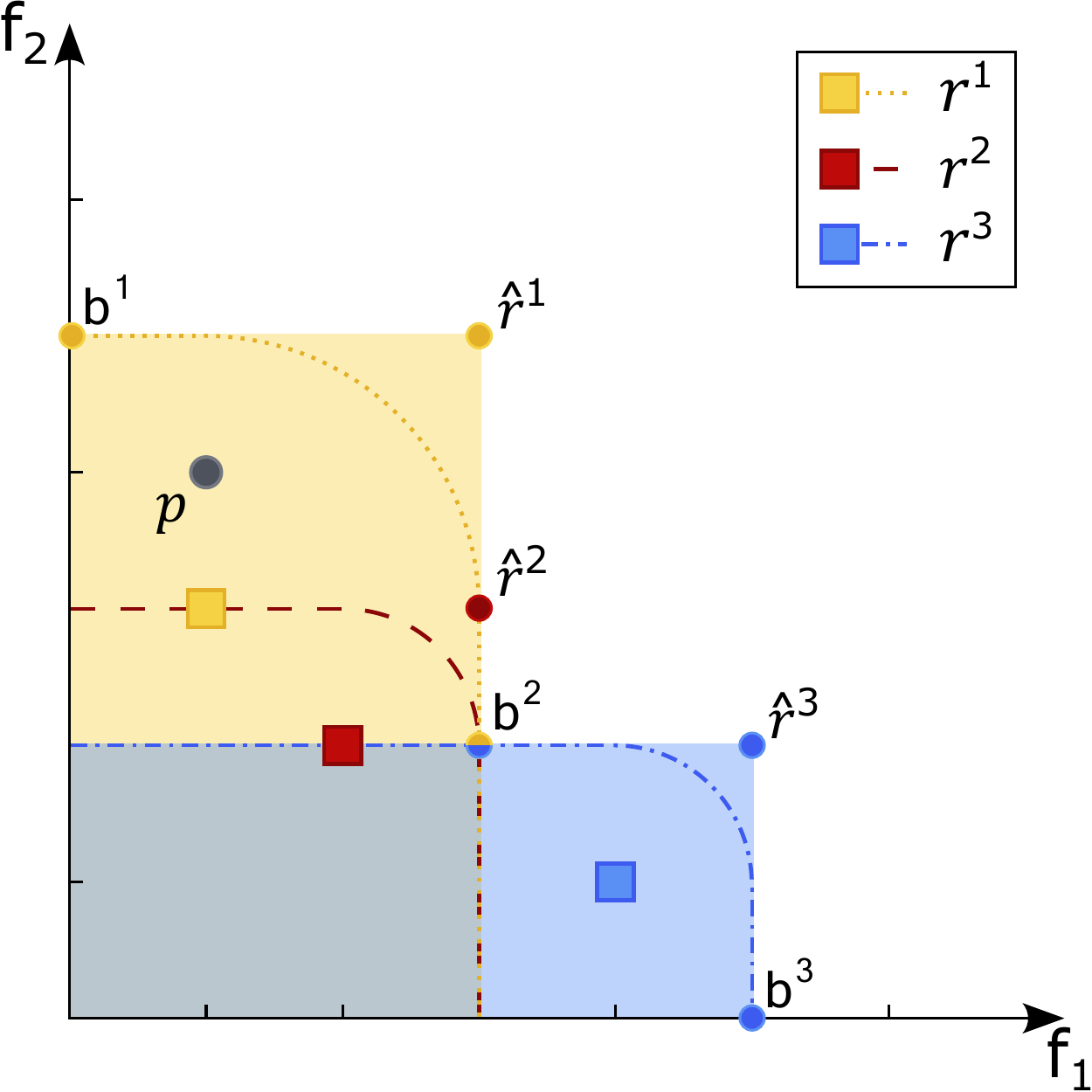}
    \caption{Local lower bounds}\label{fig:MRP2}
    \end{subfigure}
    \caption[3 Reference Points Example]{Example of 3 reference points $r^1,r^2,r^3$ (squares), feasible points (e.g., $p, q$) and regions dominated by the local lower bounds $b^1,b^2,b^3$ (white region).}
    \label{fig:MulRefPoint}
\end{figure}

\subsection{Simultaneous Approach}
\label{sec:4igdsim}

The iterative algorithm allows to skip several redundant steps. Nevertheless, it still processes one reference point at a time. Hence, we propose a simultaneous approach that considers all reference points at once. Instead of iteratively updating the closest point to each reference point $r^j \in R$, this method constructs clauses so that the next solution $p$ found by the SAT solver is closer to at least one reference point. This typically results in smaller blocked regions in the objective space per iteration. However, these can be permanently blocked by adding the corresponding clauses directly to the formula $\phi$.

The main challenge of the simultaneous approach lies in defining a set of clauses that filters out as many irrelevant points as possible without blocking any that could help minimise IGD$^+(P, R)$. To achieve this, the algorithm first computes, for each reference point $r^i$ (where $i\in\{1,\dots,m\}$), the upper right corner $\hat{r}^i=(r^i_1+\ell^i_{min},\dots,r^i_d+\ell^i_{min})$ of the region containing the points closer to $r^i$ than $\ell^i_{min}$. Then, the set $B$ of local lower bounds~\cite{DBLP:journals/eor/KlamrothLV15,DBLP:journals/eor/DachertKLV17} is computed given the set of corner points $\hat{R}=\{\hat{r}^1,\dots,\hat{r}^m\}$. The set $B$ dominates the region that contains all points that do not dominate any of the corner points. Hence, such region only contains points that are farther away from any of the reference points than the respective distances. Therefore, by blocking the region dominated by each of the lower local bounds, we block (only) a region that does not contain any important points.

Figure~\ref{fig:MulRefPoint} illustrates an example with 3 reference points ($R = \{r^1, r^2, r^3\}$) with distances $\{\ell^1, \ell^2, \ell^3\}$ to point $q$ and the respective set of corner points $\hat{R}=\{\hat{r}^1,\hat{r}^2,\hat{r}^3\}$, and the set of local lower bounds $B = \{b^1, b^2, b^3\}$ to be computed. To obtain the set of corner points $\hat{R}$, each reference point $r^i$ is offset by adding its corresponding distance $\ell^i$ to each objective to obtain the upper corner point $\hat{r}^i=(r^i_1 + \ell^i, \ldots, r^i_d + \ell^i)$.
Then, the corner points that are dominated by another corner point (under the dominance relation for maximisation) are discarded.
Finally, the set of local lower bounds $B$ is computed from the remaining corner points ($\{\hat{r}^1,\hat{r}^3\}$ in the example). Note that $B$ dominates the white region in Figure~\ref{fig:MRP2}, which is the region that will be blocked.
\begin{algorithm}[t]
\footnotesize
\caption[IGD$^+$Sim]{Simultaneous approach to compute the set $P$ that minimises IGD$^+(P,R)$ given the reference set $R$.}
\label{alg:min_igd_sim}
\begin{algorithmic}[1]
\REQUIRE $\phi, f = \{f^1, \ldots, f^d\}, Y, R = \{r^1, \ldots, r^m\}$
\ENSURE $P = \{(\nu^1, f(\nu^1)), \ldots, (\nu^m, f(\nu^m))\}$
\STATE $L = \{\ell_{min}^1,~\ldots,~\ell_{min}^m\} \gets \{\infty,~\ldots,~\infty\}$
\STATE $(\nu^1, \ldots, \nu^m) \gets (null, \ldots, null)$
\STATE $(p^1, \ldots, p^m) \gets (null, \ldots, null)$\label{line:p_init_sim}
\REPEAT
    \STATE $(s, \nu) \gets \text{SAT}(\phi)$
    \IF{$s = \mbox{\tt SAT}$}
        \STATE $p \gets f(\nu)$
        \STATE $\phi \gets \phi \cup \texttt{blockRegion}(Y, \{p\})$
        \STATE $\hat{R} \gets \emptyset$\label{line:r_emptyset}
        \FOR{$i \gets 1$ to $m$}\label{line:loop_sim}
            \IF{$\delta(r^i, p) \leq \ell_{min}^i$}
                \STATE $(\nu^i, p^i, \ell_{min}^i) \gets (\nu, p, \delta(r^i, p))$
                \STATE $\hat{R} \gets \hat{R} \cup \{(r^i_1 + \incfloor{\ell^i_{min}}, \ldots, r^i_d + \incfloor{\ell^i_{min}})$\}\label{line:r_fill}
            \ENDIF
        \ENDFOR\label{line:end_loop_sim}
        \STATE $B \gets \texttt{localBounds}(\hat{R})$\label{line:lowerbounds}
        \STATE $\phi \gets \phi \cup \texttt{blockRegion}(Y, B)$\label{line:blockr_igd+_sim}
    \ENDIF
\UNTIL{$s = \mbox{\tt UNSAT} \lor \forall_{\ell \in L}~\ell = 0$}\label{line:unsat_igd+_sim}
\RETURN $P = \{(\nu^1, p^1), \ldots, (\nu^m, p^m)\}$
\end{algorithmic}
\end{algorithm}
The full simultaneous approach is presented in Algorithm~\ref{alg:min_igd_sim}. It is similar to the iterative version (Algorithm~\ref{alg:min_igd_itr}) with the changes described in the previous example. The set of corner points $\hat{R}$ is now initialised and computed in lines~\ref{line:r_emptyset} and~\ref{line:r_fill}, respectively. This set is then passed to the \texttt{localBounds} function, which filters out unnecessary points and returns the set of local lower bounds (line~\ref{line:lowerbounds}). Finally, the \texttt{blockRegion} function is used once again to generate one clause for each computed local lower bound. This set of clauses is added permanently to $\phi$, blocking the region outside of the highlighted area in Figure~\ref{fig:MRP2}.

\section{Evaluation}\label{sec:5}

This section analyses the proposed algorithms considering different reference set sizes to assess their performance. Currently, the only way in the literature to obtain a subset of $m$ solutions minimizing the IGD$^+$ is to first enumerate the Pareto front. Hence, the proposed algorithms are compared with the exact version of \texttt{mcsmo}~\cite{guerreiro2023exact} and \texttt{scuttle}\footnote{\url{https://bitbucket.org/coreo-group/scuttle/src/main/}}~\cite{jabs2026scuttle}, a MaxSAT-
based tool tailored for MOBO problems, running the P-minimal algorithm~\cite{soh2017solving}. Section~\ref{sec:5exp} details the experimental setup, 
and Section~\ref{sec:5res} presents the results. 
\begin{figure}[t]
    \centering
    \includegraphics[scale=0.4]{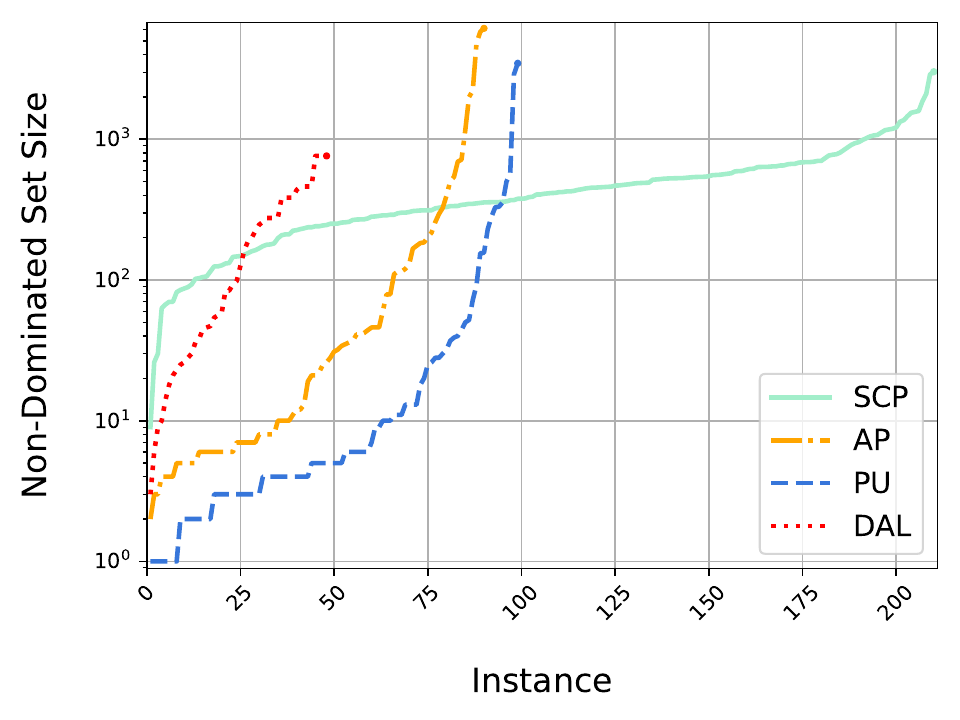}
    \caption[Non-dominated Set Sizes]{Non-dominated set sizes for all instances.}
    \label{fig:NDS}
\end{figure}
\begin{figure*}[t]
    \centering
    \begin{subfigure}{0.24\textwidth}
        \includegraphics[width=\linewidth]{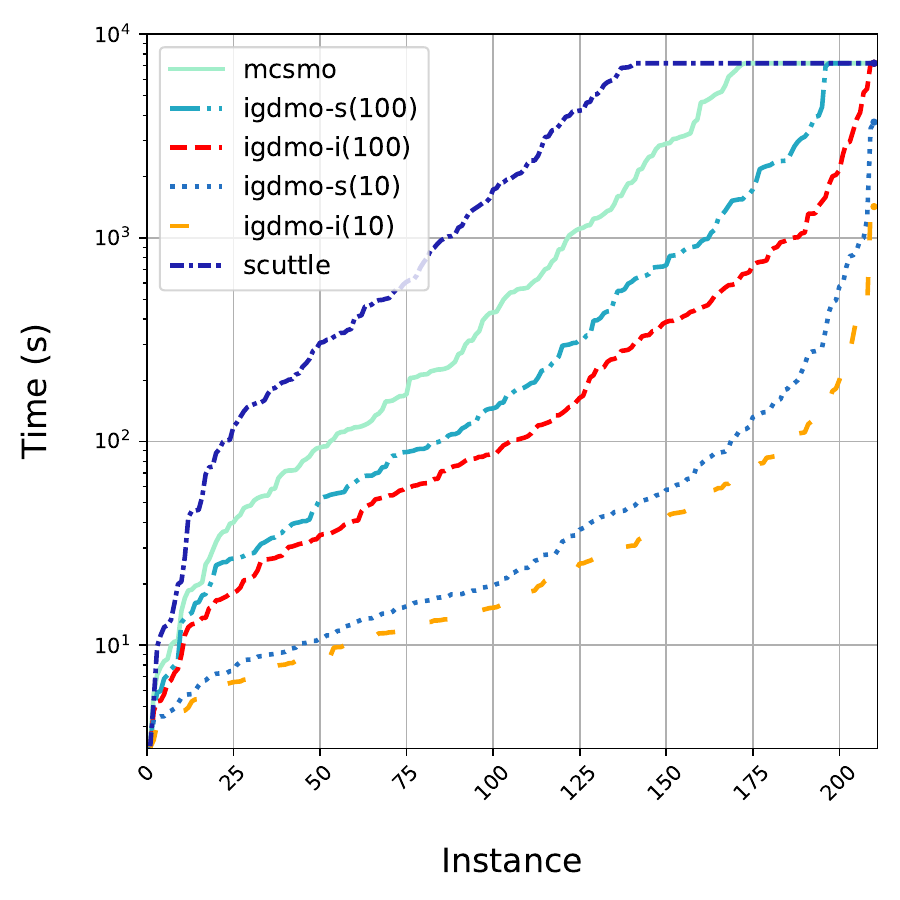}
        \caption{Set Covering Problem}\label{fig:SCI}
    \end{subfigure}
    \hfill
    \begin{subfigure}{0.24\textwidth}
        \includegraphics[width=\linewidth]{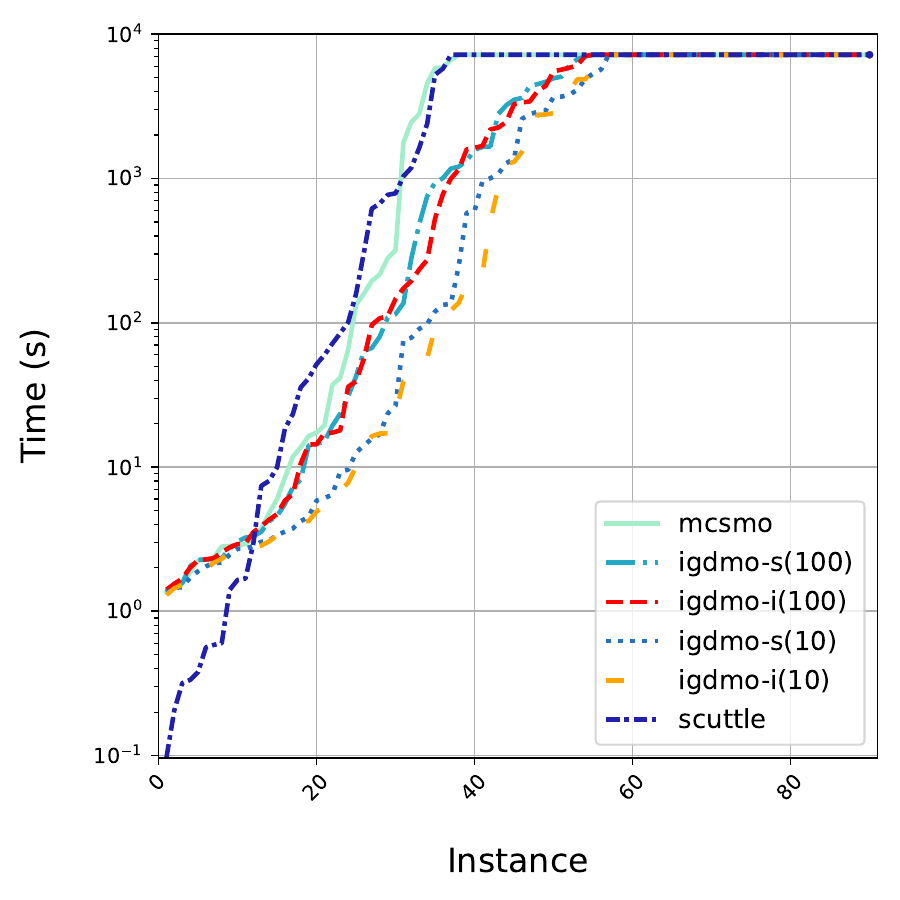}
        \caption{Assignment Problem}\label{fig:API}
    \end{subfigure}
    \hfill
    \begin{subfigure}{0.24\textwidth}
        \includegraphics[width=\linewidth]{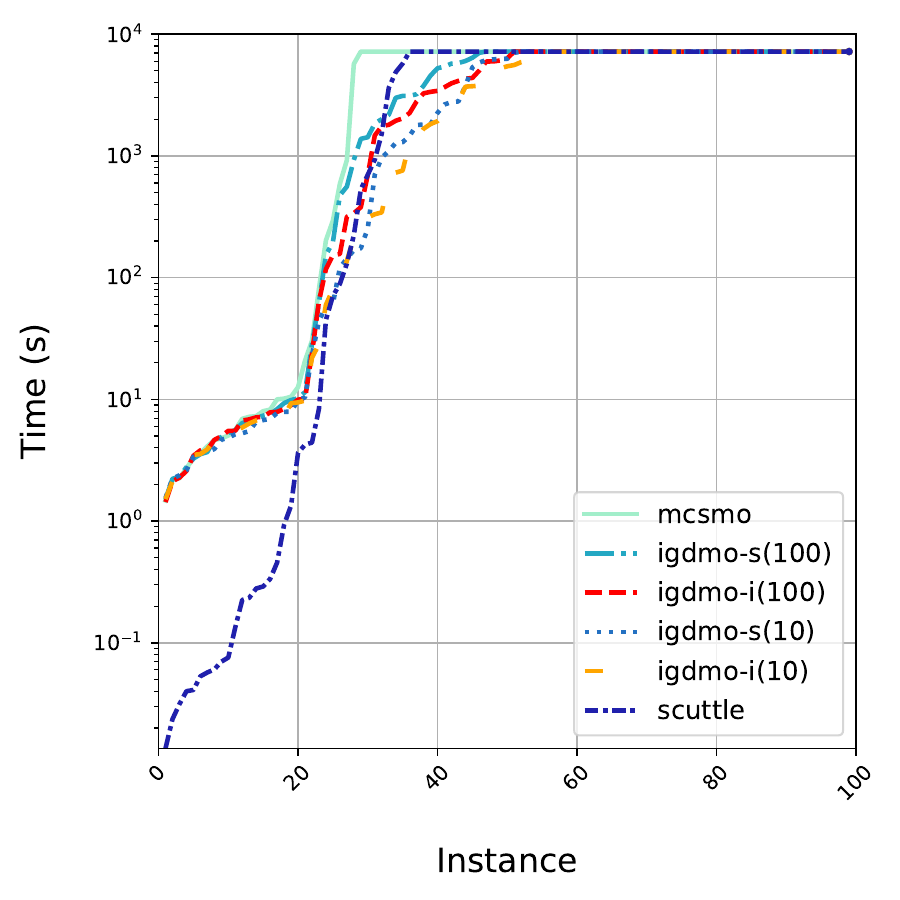}
        \caption{Package Upgradeability}\label{fig:PACKUPI}
    \end{subfigure}
    \hfill
    \begin{subfigure}{0.24\textwidth}
        \includegraphics[width=\linewidth]{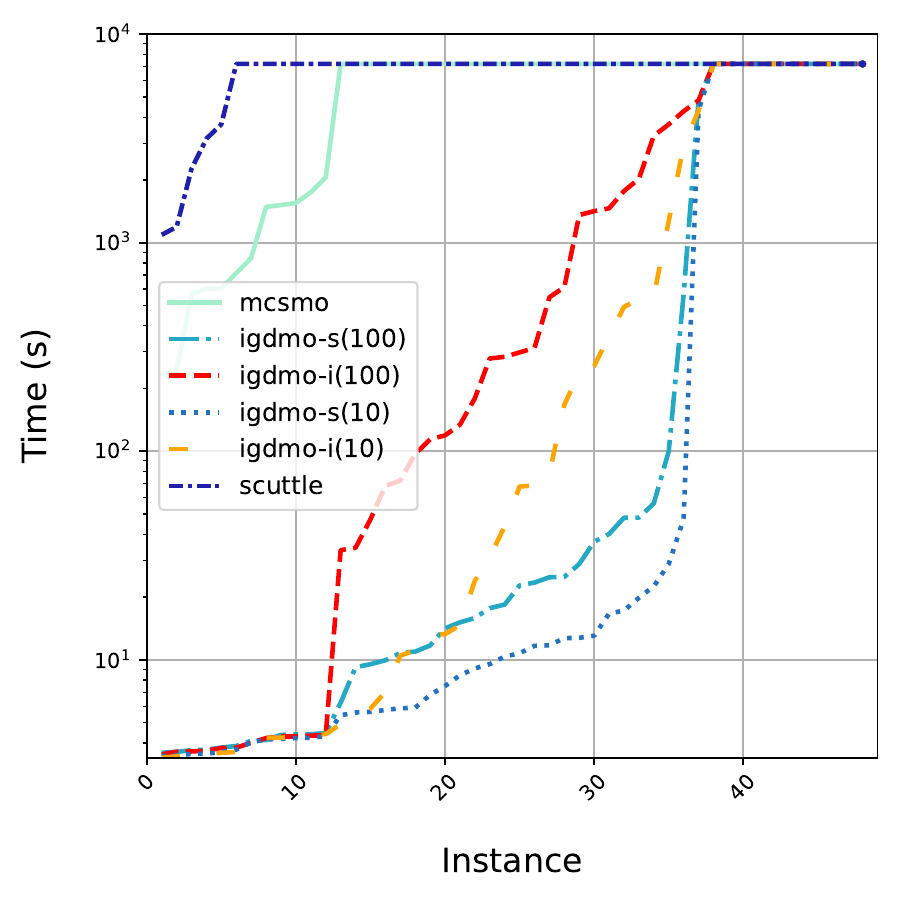}
        \caption{Development Assurance Level}\label{fig:DALI}
    \end{subfigure}
    \caption[Algorithm Times]{Runtime comparison for different types of benchmark instances.}
    \label{fig:Times}
\end{figure*}

\subsection{Experimental Setup}
\label{sec:5exp}

Our new algorithms are implemented in the \texttt{igdmo} framework\footnote{\url{https://github.com/b1sharp/Open-WBO-IGDMO}} built on top of \texttt{Open-WBO}~\cite{martins2014open}. The code structure and the encodings follow similar design principles as the 
implementation of \texttt{mcsmo}~\cite{guerreiro2023exact}. 
Both the iterative (Algorithm~\ref{alg:min_igd_itr}) and the simultaneous (Algorithm~\ref{alg:min_igd_sim}) approaches are tested and labelled \texttt{igdmo-i} and \texttt{igdmo-s}, respectively. For \texttt{igdmo-s}, 
the \texttt{local-bounds-mo} software\footnote{\url{https://github.com/gaplopes/local-bounds-mo}}~\cite{localboundsmo} was used to compute the local lower bounds.

The reference set size, $m$, is the main parameter of the
\texttt{igdmo} algorithm, which is specified as $(m)$ shown after the name of the algorithm variant. 
For example, the simultaneous version with a reference set of size $m = 10$ is labelled \texttt{igdmo-s$(10)$}.
To build a reference set that simulates reasonable DM preferences for a given instance, we first run \texttt{mcsmo} and \texttt{scuttle} 
to obtain (an approximation of) the Pareto front for that instance. We then obtain a reference set for each test instance by running the LazyHSS (Lazy Hypervolume Subset Selection) Algorithm\footnote{\url{https://chmura.put.poznan.pl/s/PCETS9cRRR0Keil}}~\cite{jaszkiewicz2025lazy} to select a reasonably well-distributed subset of (at most) $m$ points from this approximation set. 

The algorithms are evaluated on generated instances for two classic MOBO problems. 
A total of 210 instances of the multi-objective Set Covering problem (SCP)~\cite{bergman2016multiobjective} were generated as described in~\cite{guerreiro2023exact}. 
The instances contain 2 to 5 objectives with inversely correlated objective functions to test the algorithms with large Pareto fronts.
For the multi-objective Assignment Problem (AP), 90 instances were generated. These contain 2 to 4 objective functions and were generated using both random and inversely correlated objective costs, with cost coefficients sampled uniformly from varying value ranges.

The algorithms are also evaluated on benchmark instances for two MOBO problems. 
A total of 48 instances of the multi-objective Development Assurance Level (DAL) Allocation problem~\cite{DBLP:conf/safecomp/BieberDS11} with 7 objective functions.
Finally, a subset of 99 instances from the multi-objective Package Upgradeability (PU) benchmark set~\cite{DBLP:journals/jsat/JanotaLMM12} was used. 
The selected instances contain between 2 and 5 objective functions.

All experimental results were obtained on an Intel(R) Xeon(R) Silver 4110 CPU @ 2.10 GHz with 64 GB of memory and 32 cores running Linux Debian 10.2. The runtime was limited to 2 hours, and a memory limit of 16 GB was strictly imposed using the \texttt{runsolver}~\cite{DBLP:journals/jsat/Roussel11} tool.

\subsection{Experimental Analysis}\label{sec:5res}

We first characterize the sets of non-dominated points in each of the benchmark datasets.
Figure~\ref{fig:NDS} shows the number of non-dominated points found across all algorithms. First, observe that most instances in both SCP and DAL datasets have more than 100 non-dominated points. On the other hand, fewer than 20 of the AP and PU instances have non-dominated sets with over 100 points. In fact, the majority of the PU instances have fewer than 10 non-dominated points. Although the size of most of the Pareto fronts are not known, the sets of non-dominated solutions found by the different algorithms should provide a good approximation of the size of these fronts.

To evaluate the effectiveness of our algorithms, we consider reference set sizes with $m \in\{10,100\}$. In a real scenario, $m = 10$ is a reasonable number of points that a DM may provide, while $m = 100$ further evaluates how the proposed algorithms perform as the reference set size increases.
Figure~\ref{fig:Times} showcases how the evaluated algorithms perform in terms of runtime for each of the datasets. Each plot corresponds to one dataset family, where the runtimes of each algorithm are sorted in increasing order.

In most cases, the \texttt{igdmo} algorithms terminate before the time limit, which means that they were able to find a subset of solutions minimizing the IGD$^+$. We can also see that, across most benchmark datasets, the \texttt{igdmo} variants clearly outperform \texttt{mcsmo} and \texttt{scuttle}, particularly when the given reference set size is small (\texttt{igdmo-i$(10)$} and \texttt{igdmo-s$(10)$}). This is expected since \texttt{mcsmo} and \texttt{scuttle} enumerate the Pareto front and in many instances these fronts are large, so determining a smaller subset can be greatly advantageous in terms of runtime. Additionally, \texttt{igdmo} still performs better under larger reference set sizes (\texttt{igdmo-i$(100)$} and \texttt{igdmo-s$(100)$}) than \texttt{mcsmo} and \texttt{scuttle}. This difference is still noticeable with the SCP (Figure~\ref{fig:SCI}) and DAL (Figure~\ref{fig:DALI}) instances. On the other hand, the difference is smaller for the AP (Figure~\ref{fig:API}) and PU (Figure~\ref{fig:PACKUPI}) instances. Nevertheless, it becomes clear that the proposed \texttt{igdmo} algorithms allow for approximating the DM preferences much more effectively than having to compute the Pareto front using an off-the-shelf MOCO solver. Hence, whenever preferences are available, the new proposed algorithms are preferred and define the new state-of-the-art for these cases.

Finally, observe that the iterative approach (\texttt{igdmo-i}) is more effective than the simultaneous (\texttt{igdmo-s}) for all datasets, except in the DAL instances (Figure~\ref{fig:DALI}) where \texttt{igdmo-s} is considerably faster than \texttt{igdmo-i}. Note that \texttt{igdmo-s} needs to compute local lower bounds to build new clauses to prune the search space to all reference points simultaneously, thus adding more clauses at each iteration. However, this comes to fruition in the DAL dataset since it allows a more effective pruning of the feasible space. In the remaining datasets, the lighter iterative approach followed by \texttt{igdmo-i} is more effective.

\section{Conclusion}\label{sec:6}

Many state-of-the-art algorithms aim to compute the full Pareto front, which can be computationally expensive. Moreover, if the Pareto front is very large, the Decision Maker (DM) cannot effectively analyse a big solution set. However, often the DM can easily formalise preferences as reference points in the objective space that define trade-offs between the different objective functions. Hence, in this paper, we propose new SAT-based approaches to compute a set of solutions that satisfies the DM preferences as best as possible. 

The proposed algorithms use the IGD$^+$ indicator to guide the search towards the preferred points. This indicator was used due to its weak Pareto-compliance, low computational cost, and the simplicity to incorporate preference information based on reference points.
The experimental results confirm that the proposed algorithms compute the approximations to the DM preferences much faster, particularly when the Pareto front is large, than the best alternatives approaches in state-of-the-art which require enumerating the Pareto front.

\section*{Acknowledgments}
This work was supported by national funds through FCT, under projects UID/50021/2025 (DOI: 10.54499/UID/50021/2025), 2024.07127.CBM, 2022.08367.CEECIND/CP1717/CT0001 (DOI: 10.54499/2022.08367.CEECIND/CP1717/CT0001) and 2025.21153.PTDC (DOI: 10.54499/2025.21153.PTDC).

\bibliography{Bibliography}

\newpage
\appendix
\section{Blocking the region dominated by a point}\label{appendix:block_region}

The \texttt{blockRegion} function is used to generate a set of clauses $\phi$ to block the region weakly dominated by a set of points $A$. The variables in the unary encoding, $Y$, are used in the construction of the clauses. Recall that (see Section~\ref{sec:3maxsat}), for each value $v$ that the $i$-th objective function can take, there is a unary variable $y_{i,v}$ that represents whether $f_i(\nu) \geqslant    v$ holds ($y_{i,v}=1$) or not  ($y_{i,v}=0$) for some assignment $\nu$. Let $Y_i$ denote the set of all such variables, i.e., $Y_i=\{y_{i,v} | v \in f_i(X)$\}, where $X$ is the set of feasible solutions. Also recall that an order encoding is also used which ensures that if $y_{i,v} = 1$, then $y_{i,v'} = 1$ for all $v' < v$. Finally, let $Y$ denote the set of unary variables for all objective function, i.e., $Y=\{Y_1,\dots,Y_d\}$.

Algorithm~\ref{alg:block_region} details the procedure to build the set of clauses $\phi$ that blocks the region weakly dominated by the point set $A$. For each point $a \in A$, the algorithm creates a clause $c$ to block the region weakly dominated by the point $a$. This is done by finding, for each objective function $f_i$, the order-encoding variable associated with the smallest represented objective value greater than or equal to $a_i$ (value $v$ in line~\ref{alg:block_region:v}) and then adding the corresponding literal $y_{i,v}$ to $c$ (see line~\ref{alg:block_region:c}). Note that $a_i$ is not necessarily a value that function $f_i$ can take, that is, it may be the case that $a_i \notin f_i(X)$. After generating a clause for each point in $A$ and adding it to $\phi$ (see line~\ref{alg:block_region:phi}), the set of clauses $\phi$ is returned.

\begin{algorithm}[h]
\footnotesize
\caption[\texttt{blockRegion}]{Given a point set $A$ and the unary encoding $Y$, returns a set of clauses $\phi$ such that the region weakly dominated by $A$ is blocked}
\label{alg:block_region}
\begin{algorithmic}[1]
\REQUIRE $Y, A$
\ENSURE $\phi$
\STATE $\phi \gets \emptyset$
\FOR{$a \in A$}
    \STATE $c \gets \emptyset$
    \FOR{$i \gets 1$ to $d$}
    \STATE $v \gets \min\{v' \in f_i(X) \mid v' \geqslant a_i, y_{i,v'} \in Y_i\}$ \label{alg:block_region:v}
    \STATE $c \gets c \cup \{y_{i,v}\}$ \label{alg:block_region:c}
    \ENDFOR
    \STATE $\phi \gets \phi \cup \{c\}$ \label{alg:block_region:phi}
\ENDFOR
\RETURN $\phi$
\end{algorithmic}
\end{algorithm}

\end{document}